\documentclass[11pt]{article}

\usepackage[preprint]{acl}
\usepackage{times}
\usepackage{latexsym}
\usepackage[T1]{fontenc}
\usepackage[utf8]{inputenc}
\usepackage{microtype}
\usepackage{inconsolata}
\usepackage{graphicx}
\usepackage{amsmath,amssymb,amsthm}
\usepackage{booktabs}
\usepackage{multirow}
\usepackage{algorithm}
\usepackage{algpseudocode}
\usepackage{xcolor}
\usepackage{tikz}
\usetikzlibrary{arrows.meta,calc,positioning}
\usepackage{fontawesome5}

\newtheorem{theorem}{Theorem}
\newtheorem{proposition}{Proposition}
\newtheorem{assumption}{Assumption}
\newcommand{\method}{\textnormal{\textsc{SparseCheck}}}
\newcommand{\contains}{\mathsf{Bad}}
\newcommand{\audit}{\mathsf{Audit}}
\newcommand{\trace}{\boldsymbol{z}}

\title{\method: Sublinear Verification and Targeted Repair\\
for Long Language-Model Reasoning Traces}

\author{
Huan Li$^{1}$,
Kaige Song$^{1}$,
Ming Wang$^{1}$,
Sijia Song$^{2}$,
Jinbo Hao$^{3}$,
Ji Sun$^{1}$\\
$^{1}$College of Information and Electrical Engineering, China Agricultural University \\
$^{2}$School of Computer Science and Engineering, South China University of Technology\\
$^{3}$School of Computer Engineering, Jiangsu Ocean University
}

\begin{document}
\maketitle

\begin{abstract}
Long reasoning traces are expensive to verify step by step, yet a failed
solution often contains only a few faulty transitions. We introduce \method{},
an inference-time algorithm for this \emph{sparse-error} regime. It queries a
black-box interval verifier, splits only intervals judged to contain an error,
and regenerates only the localized windows while preserving trusted
checkpoints. Each interval decision is a sequential probability-ratio test,
which controls the probability of missing or hallucinating an error despite
verifier noise. For a trace of \(T\) steps with \(k\) faulty steps, \method{}
uses \(O(k\log(T/k))\) interval decisions rather than \(T\) atomic checks
while reading \(O(T(1+\log k))\) step-tokens, and we prove exact localization
with probability at least \(1-\delta\) under a symmetric noisy-verifier model.
Controlled simulations over traces of up to 256 steps show 4.2--12.0\(\times\)
fewer verifier calls than stepwise verification at 10\% verifier error, with
at least 99.8\% exact localization. On four reasoning benchmarks, \method{}
reaches a 46.3\% mean score, 1.1 points above OmegaPRM, while using 39\% fewer
verifier-input tokens and retaining 81\% of the original trace; it also
localizes faulty steps more accurately than TTEL on every error type.
Verification cost should scale with the number of mistakes, not with the
length of the trace.
\end{abstract}

\section{Introduction}

\begin{figure*}[t]
\centering
\resizebox{\textwidth}{!}{
\definecolor{cBlue}{HTML}{2563EB}
\definecolor{cSlate}{HTML}{475569}
\definecolor{cRed}{HTML}{DC2626}
\definecolor{cOrange}{HTML}{EA580C}
\definecolor{cGreen}{HTML}{16A34A}
\definecolor{cTeal}{HTML}{0D9488}
\definecolor{cInk}{HTML}{1E293B}
\def\ftiny{\fontsize{7}{8}\selectfont}
\begin{tikzpicture}[
  font=\sffamily\scriptsize,
  >=Latex,
  panel/.style={rounded corners=5pt, line width=0.7pt},
  badge/.style={circle, fill=#1, text=white, inner sep=0pt,
    minimum size=4.2mm, font=\sffamily\scriptsize\bfseries},
  ptitle/.style={anchor=west, text=#1, font=\sffamily\scriptsize\bfseries},
  bigicon/.style={circle, fill=#1, text=white, inner sep=0pt,
    minimum size=8.4mm, font=\large},
  note/.style={text=cSlate, font=\sffamily\ftiny, align=center},
  chip/.style={rounded corners=6pt, line width=0.6pt, inner xsep=4pt,
    inner ysep=2.5pt, font=\sffamily\ftiny},
  vote/.style={circle, fill=#1, text=white, inner sep=0pt,
    minimum size=3.4mm, font=\tiny},
]
\def\H{4.45}

\draw[panel, draw=cBlue!35,   fill=cBlue!3]   (0,0)     rectangle (3.3,-\H);
\draw[panel, draw=cSlate!35,  fill=cSlate!3]  (3.7,0)   rectangle (7.6,-\H);
\draw[panel, draw=cRed!35,    fill=cRed!3]    (8.0,0)   rectangle (13.55,-\H);
\draw[panel, draw=cGreen!40,  fill=cGreen!3]  (13.95,0) rectangle (17.6,-\H);

\node[badge=cBlue]   at (0.36,-0.34)  {1};
\node[ptitle=cBlue]  at (0.58,-0.34)  {Long trace};
\node[badge=cSlate]  at (4.06,-0.34)  {2};
\node[ptitle=cSlate] at (4.28,-0.34)  {Audit an interval};
\node[badge=cRed]    at (8.36,-0.34)  {3};
\node[ptitle=cRed]   at (8.58,-0.34)  {Split only positive intervals};
\node[badge=cGreen]  at (14.31,-0.34) {4};
\node[ptitle=cGreen] at (14.53,-0.34) {Repair locally};

\foreach \x in {3.5, 7.8, 13.75}
  \node[text=cSlate!60, font=\large] at (\x,-2.2) {\faChevronRight};

\node[bigicon=cBlue] at (0.7,-1.15) {\faRobot};
\node[anchor=west, align=left, text=cInk] at (1.2,-1.0)
  {\textbf{Trace} $z_{1:T}$};
\node[anchor=west, note, align=left] at (1.2,-1.3)
  {checkpoints $s_{0:T}$};

\foreach \i in {1,...,16} {
  \pgfmathsetmacro{\col}{mod(\i-1,8)}
  \pgfmathsetmacro{\row}{int((\i-1)/8)}
  \pgfmathsetmacro{\cx}{0.42+0.35*\col}
  \pgfmathsetmacro{\cy}{-2.0-0.45*\row}
  \ifnum\i=5
    \node[draw=cRed, dashed, fill=white, rounded corners=1.5pt,
      line width=0.7pt, minimum size=3mm, inner sep=0pt,
      text=cRed, font=\tiny\bfseries] at (\cx,\cy) {?};
  \else\ifnum\i=7
    \node[draw=cRed, dashed, fill=white, rounded corners=1.5pt,
      line width=0.7pt, minimum size=3mm, inner sep=0pt,
      text=cRed, font=\tiny\bfseries] at (\cx,\cy) {?};
  \else
    \node[draw=cSlate!60, fill=white, rounded corners=1.5pt,
      line width=0.5pt, minimum size=3mm, inner sep=0pt,
      text=cSlate, font=\tiny] at (\cx,\cy) {\i};
  \fi\fi
}
\node[note] at (1.65,-3.05)
  {$T=16$, $k=2$ hidden errors};

\node[chip, draw=cSlate!50, fill=white, text=cSlate] at (1.65,-3.6)
  {\faListOl\ stepwise: $T$ decisions};
\node[note] at (1.65,-4.05) {errors are sparse: $k\ll T$};

\node[chip, draw=cSlate!50, fill=white, text=cInk] (in) at (5.65,-0.85)
  {$x,\ s_{\ell-1},\ z_{\ell:r},\ s_r$};
\node[bigicon=cSlate, minimum size=7.4mm, font=\normalsize] (ver)
  at (4.35,-1.55) {\faGavel};
\node[anchor=west, align=left, text=cInk] at (4.75,-1.45)
  {\textbf{Interval verifier} $V$};
\node[anchor=west, note, align=left] at (4.75,-1.75)
  {``any invalid step?''};
\draw[->, line width=0.6pt, draw=cSlate!60] (in.west) -| (ver.north);

\foreach \v/\x in {1/4.25, 1/4.8, 0/5.35, 1/5.9, 1/6.45} {
  \ifnum\v=1
    \node[vote=cRed] at (\x,-2.25) {\faTimes};
  \else
    \node[vote=cGreen] at (\x,-2.25) {\faCheck};
  \fi
}
\node[note, anchor=west] at (6.7,-2.25) {votes};

\draw[cSlate!50, line width=0.4pt] (4.0,-2.6) -- (4.0,-3.75);
\draw[cSlate!50, line width=0.4pt] (4.0,-3.175) -- (6.95,-3.175);
\draw[cRed, dashed, line width=0.6pt] (4.0,-2.7) -- (6.95,-2.7)
  node[right, text=cRed, font=\sffamily\ftiny, inner sep=1pt] {$+\tau$};
\draw[cGreen, dashed, line width=0.6pt] (4.0,-3.65) -- (6.95,-3.65)
  node[right, text=cGreen, font=\sffamily\ftiny, inner sep=1pt] {$-\tau$};
\draw[cInk, line width=0.9pt]
  (4.0,-3.175) -- (4.25,-3.017) -- (4.8,-2.858) -- (5.35,-3.017)
  -- (5.9,-2.858) -- (6.45,-2.7);
\foreach \x/\y in {4.25/-3.017, 4.8/-2.858, 5.35/-3.017, 5.9/-2.858}
  \fill[cInk] (\x,\y) circle (0.035);
\fill[cRed] (6.45,-2.7) circle (0.06);
\node[note, rotate=90] at (3.85,-3.175) {LLR $\Lambda$};
\node[note] at (5.65,-4.05)
  {SPRT stops at $|\Lambda|\geq\tau$,\\$\delta_{\mathrm{loc}}=\delta/(2T-1)$};

\def\cx#1{8.3+0.3*(#1-1)}
\newcommand{\ivl}[5]{
  \pgfmathsetmacro{\xa}{8.3+0.3*(#1-1)+0.02}
  \pgfmathsetmacro{\xb}{8.3+0.3*#2-0.02}
  \ifnum#4=1
    \draw[rounded corners=2pt, draw=cRed, fill=cRed!12, line width=0.7pt]
      (\xa,#3-0.16) rectangle (\xb,#3+0.16);
  \else
    \draw[rounded corners=2pt, draw=cGreen, fill=cGreen!12, line width=0.7pt]
      (\xa,#3-0.16) rectangle (\xb,#3+0.16);
  \fi
  \coordinate (#5) at ({(\xa+\xb)/2},#3);
}
\ivl{1}{16}{-0.95}{1}{n0}
\ivl{1}{8}{-1.55}{1}{n1}
\ivl{9}{16}{-1.55}{0}{n2}
\ivl{1}{4}{-2.15}{0}{n3}
\ivl{5}{8}{-2.15}{1}{n4}
\ivl{5}{6}{-2.75}{1}{n5}
\ivl{7}{8}{-2.75}{1}{n6}
\ivl{5}{5}{-3.35}{1}{n7}
\ivl{6}{6}{-3.35}{0}{n8}
\ivl{7}{7}{-3.35}{1}{n9}
\ivl{8}{8}{-3.35}{0}{n10}

\foreach \p/\c in {n0/n1, n0/n2, n1/n3, n1/n4, n4/n5, n4/n6,
                   n5/n7, n5/n8, n6/n9, n6/n10}
  \draw[cSlate!50, line width=0.5pt] ($(\p)+(0,-0.16)$) -- ($(\c)+(0,0.16)$);

\node[text=cRed, font=\sffamily\ftiny\bfseries] at (n0) {$[1,16]$};
\node[text=cRed, font=\sffamily\ftiny] at (n1) {$[1,8]$};
\node[text=cGreen!60!black, font=\sffamily\ftiny] at (n2)
  {\faCheck\ $[9,16]$};
\node[text=cGreen!60!black, font=\sffamily\ftiny] at (n3) {\faCheck\ $[1,4]$};
\node[text=cRed, font=\sffamily\ftiny] at (n4) {$[5,8]$};
\node[text=cRed, font=\tiny] at (n5) {$[5,6]$};
\node[text=cRed, font=\tiny] at (n6) {$[7,8]$};
\node[text=cRed, font=\tiny\bfseries] at (n7) {5};
\node[text=cGreen!60!black, font=\tiny] at (n8) {6};
\node[text=cRed, font=\tiny\bfseries] at (n9) {7};
\node[text=cGreen!60!black, font=\tiny] at (n10) {8};

\fill[cRed!12, draw=cRed, rounded corners=1pt] (11.1,-1.98) rectangle (11.3,-2.12);
\node[note, anchor=west] at (11.35,-2.05) {positive: split};
\fill[cGreen!12, draw=cGreen, rounded corners=1pt] (11.1,-2.28) rectangle (11.3,-2.42);
\node[note, anchor=west] at (11.35,-2.35) {clean: certified};
\node[chip, anchor=west, draw=cRed, fill=white, text=cRed,
  font=\sffamily\ftiny\bfseries] at (11.0,-2.75)
  {\faSearch\ $\widehat E=\{5,7\}$};
\node[note, anchor=west, align=left] at (11.0,-3.3)
  {11 interval decisions\\vs.\ 16 atomic checks};
\node[note] at (10.78,-4.0)
  {clean intervals are never revisited;\\$O(k\log(T/k))$ decisions in total};

\foreach \i in {1,...,16} {
  \pgfmathsetmacro{\cxx}{14.2+0.2*(\i-1)}
  \ifnum\i=5
    \node[draw=cGreen, fill=cGreen!18, rounded corners=1pt, line width=0.8pt,
      minimum width=1.7mm, minimum height=3.2mm, inner sep=0pt]
      (r\i) at (\cxx,-1.45) {};
  \else\ifnum\i=7
    \node[draw=cGreen, fill=cGreen!18, rounded corners=1pt, line width=0.8pt,
      minimum width=1.7mm, minimum height=3.2mm, inner sep=0pt]
      (r\i) at (\cxx,-1.45) {};
  \else
    \node[draw=cSlate!50, fill=cSlate!8, rounded corners=1pt, line width=0.4pt,
      minimum width=1.7mm, minimum height=3.2mm, inner sep=0pt]
      (r\i) at (\cxx,-1.45) {};
  \fi\fi
}
\node[text=cGreen!70!black, font=\sffamily\ftiny\bfseries, above=1pt of r5]
  {\faRedo};
\node[text=cGreen!70!black, font=\sffamily\ftiny\bfseries, above=1pt of r7]
  {\faRedo};
\node[note, anchor=west] at (14.1,-1.85)
  {\textcolor{cSlate}{\faLock}\ trusted steps kept};

\draw[rounded corners=2.5pt, draw=cGreen!50, fill=white,
  line width=0.6pt] (14.15,-2.2) rectangle (17.4,-3.2);
\node[anchor=west, text=cGreen!70!black, font=\sffamily\ftiny\bfseries]
  at (14.22,-2.38) {\faRedo\ constrained rewrite};
\node[anchor=west, note, align=left] at (14.25,-2.8)
  {regenerate $z_{\ell:r}$ between\\trusted $s_{\ell-1}$ and $s_r$};

\node[note] at (15.78,-3.7)
  {merge radius-$h$ windows;\\expand or fall back if needed};

\draw[->, line width=1pt, draw=cRed!70, dashed, rounded corners=6pt]
  (15.78,-\H) -- (15.78,-4.85) -- (10.78,-4.85) -- (10.78,-\H);
\node[fill=white, rounded corners=3pt, inner sep=2pt, text=cRed!80!black,
  font=\sffamily\ftiny\bfseries] at (13.28,-4.85)
  {\faRedo\ \ re-audit repaired windows};
\end{tikzpicture}}
\caption{\textbf{Overview of \method{}.} (1)~A long trace contains a few
unknown faulty steps. (2)~An interval verifier judges whether a block of steps
between two checkpoints contains an error; repeated votes are combined by an
SPRT until the log-likelihood ratio crosses $\pm\tau$. (3)~Starting from the
full trace, only intervals judged positive are split, and clean intervals are
certified and never revisited; here 11 interval decisions localize both errors
instead of 16 atomic checks. (4)~Each localized step is regenerated within a
small window that connects trusted checkpoints, and repaired windows are
audited again.}
\label{fig:overview}
\end{figure*}
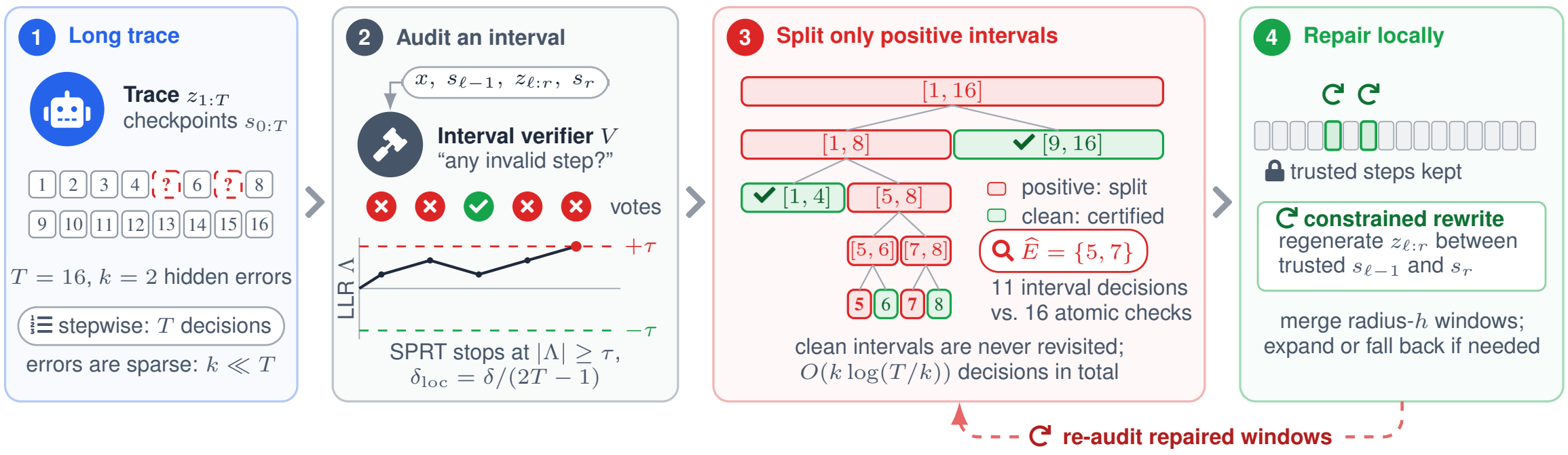

Explicit intermediate reasoning improves language-model performance on
multi-step problems \citep{wei2022chain}, and sampling multiple reasoning
paths can further improve answer accuracy \citep{wang2023selfconsistency}.
The resulting traces, however, can span hundreds or thousands of tokens.
Inference-time scaling therefore creates a second problem after generation:
how should a system efficiently determine \emph{where} a failed trace went
wrong?

Existing approaches occupy two expensive extremes.
Outcome verifiers inspect only the final answer and provide no local credit
\citep{cobbe2021training}. Process reward models score every step, but require
dense supervision or Monte Carlo annotation
\citep{lightman2023verify,uesato2022solving,wang2024mathshepherd}.
Tree-search methods use intermediate values to select partial solutions
\citep{yao2023tree,zhou2023lats}, while recent error-localization methods use
rollouts, feedback-conditioned token probabilities, or training objectives to
find an early critical error
\citep{luo2024omegaprm,liang2026elpo,chitale2026ttel}.
These methods primarily target the \emph{first} irrecoverable error.

We ask a different algorithmic question:
\emph{if a completed trace contains a small unknown set of faulty steps, can
all of them be localized without checking every step?}
This setting is natural for tool-augmented, mathematical, and structured
reasoning traces in which most state transitions remain useful even when the
final answer is wrong.
It also makes the sparsity assumption operational: verification should scale
with the number of faulty transitions \(k\), rather than trace length \(T\).

\method{} treats verification as noisy adaptive group testing.
An interval verifier receives a state checkpoint and a contiguous block of
reasoning steps, then judges whether the block contains any invalid
transition.
A negative interval is certified as clean; a positive interval is bisected.
Only positive branches are refined until singleton faulty steps are reached.
Because language-model verifiers are stochastic and miscalibrated, a single
verdict is unsafe.  We wrap each interval query in a sequential
probability-ratio test (SPRT; \citealp{wald1945sequential}) and allocate a
global risk budget across the binary interval tree.
Localized steps are then regenerated in small windows between trusted
checkpoints (Figure~\ref{fig:overview}).

Our contributions are:

\begin{itemize}
    \item We formulate sparse reasoning-error localization as noisy adaptive
    group testing and propose \method, a black-box inference-time algorithm
    that localizes multiple errors and performs constrained local repair.
    \item We prove a \(O(k\log(T/k))\) interval-decision bound, an
    \(O(T(1+\log k))\) audited-token bound, and a family-wise exact-recovery
    guarantee under an explicit verifier-noise assumption.
    \item We provide a reproducible controlled study that separates the
    algorithm's localization behavior from the capabilities of any particular
    proprietary model.  At \(T=256\) and 10\% verifier error, \method{} uses
    4.2--12.0\(\times\) fewer calls than atomic verification for \(k=4\) to
    \(k=1\).
\end{itemize}

\section{Preliminaries}

\paragraph{Structured trace.}
Let a reasoning trace be
\(\trace=(z_1,\ldots,z_T)\), where each \(z_t\) is a semantic step that
transforms state \(s_{t-1}\) into \(s_t\).
States may be explicit program states, tool observations, equations, or
compact natural-language checkpoints.
There is an unknown error set \(E\subseteq[T]\), with \(k=|E|\), containing
steps that do not validly transform their input state.
Our goal is to recover \(E\), then modify as little of the trace as possible.

\paragraph{Interval verifier.}
For an interval \(I=[\ell,r]\), define
\[
  \contains(I)=\mathbb{1}\{E\cap I\neq\emptyset\}.
\]
We assume access to a stochastic verifier
\(V(x,s_{\ell-1},z_{\ell:r},s_r)\in\{0,1\}\), where \(x\) is the problem.
The desired output is \(\contains(I)\): one means that the block contains at
least one invalid transition.
The endpoint \(s_r\) lets the verifier check both local derivation validity
and whether the block reaches its claimed checkpoint.

\begin{assumption}[Symmetric interval noise]
\label{ass:noise}
Conditional on the trace, repeated verifier samples are independent and
\[
\Pr[V(I)\neq\contains(I)]\leq\epsilon
\quad\text{for a known }\epsilon<\tfrac12.
\]
\end{assumption}

The symmetric model is deliberately simple: it exposes the statistical core
of the method and yields auditable guarantees.
The Limitations section discusses correlated and interval-dependent
errors.

\paragraph{Cost measures.}
We report (i) verifier calls, which capture latency and API overhead, and
(ii) audited step-tokens, the total number of trace steps included across
interval queries.
The latter prevents a misleading speedup obtained by replacing many short
queries with many full-trace queries.

\section{\method}
\label{sec:method}

\method{} has three components: an interval audit that turns repeated noisy
verifier verdicts into a reliable decision
(Section~\ref{sec:audit}), an adaptive splitting procedure that applies the
audit only where an error may remain (Section~\ref{sec:split}), and a repair
step that rewrites only the localized windows (Section~\ref{sec:repair}).
Figure~\ref{fig:overview} illustrates all three on a 16-step trace.

\subsection{Steps, Checkpoints, and Interval Queries}

A step is the smallest unit that the method may certify or rewrite.
In mathematical traces, steps are delimited by displayed equations and
discourse markers; in code traces, by statements and execution events; and in
tool trajectories, by actions and their observations.
Each step boundary carries a checkpoint \(s_t\), such as the current equation,
program state, or tool observation, that summarizes what later steps may rely
on.
An interval query for \(I=[\ell,r]\) shows the verifier the problem, the
checkpoint \(s_{\ell-1}\) before the block, the steps \(z_{\ell:r}\), and the
claimed checkpoint \(s_r\) after the block.
The verifier answers \texttt{CLEAN} only if every transition in the block is
valid and \(s_r\) follows from \(s_{\ell-1}\); otherwise it answers
\texttt{CONTAINS\_ERROR}.
Only the first label is used, so a query costs one verifier call and reads
\(r-\ell+1\) steps plus two checkpoints.

\subsection{Risk-Controlled Interval Auditing}
\label{sec:audit}

For each interval, \method{} repeatedly samples the verifier and accumulates a
log-likelihood ratio.
Under Assumption~\ref{ass:noise}, a verdict of ``contains an error'' contributes
\(a=\log((1-\epsilon)/\epsilon)\), and a clean verdict contributes \(-a\).
After \(n\) samples with \(n_1\) positive and \(n_0\) clean verdicts, the ratio
is therefore \(\Lambda_n=a(n_1-n_0)\).
Sampling stops when the magnitude exceeds
\[
  \tau=\log\frac{1-\delta_{\mathrm{loc}}}{\delta_{\mathrm{loc}}},
\]
returning the corresponding sign.
This is the classical SPRT for two symmetric Bernoulli hypotheses.
We set \(\delta_{\mathrm{loc}}=\delta/(2T-1)\), because a balanced binary
interval tree contains at most \(2T-1\) nodes.

The stopping rule has a simple reading: the audit ends as soon as one verdict
leads the other by \(\lceil\tau/a\rceil\) votes.
For example, with \(\epsilon=0.2\), \(\delta=0.05\), and \(T=64\), we have
\(a\approx1.39\) and \(\tau\approx7.84\), so a decision requires a lead of six
consistent votes.
An interval on which the verifier is reliable therefore resolves after about
six samples, while an ambiguous interval keeps drawing samples, and a per-interval
cap bounds the worst case.
Because \(\tau\) grows only logarithmically in \(T/\delta\), a longer trace or
a stricter risk target adds few votes per decision.

\subsection{Adaptive Splitting}
\label{sec:split}

Algorithm~\ref{alg:sparsecheck} starts with the full trace.
A clean interval is never revisited.
An interval judged positive is split into two nearly equal children.
A positive singleton is added to the error set.
The algorithm does not need to know \(k\) in advance and can stop early under
a call budget, returning unresolved positive intervals rather than unsupported
singleton claims.

In the example of Figure~\ref{fig:overview}, the trace has 16 steps with
errors at steps 5 and 7.
The audit rejects \([1,16]\), certifies \([9,16]\) and \([1,4]\) as clean, and
narrows the remaining positive intervals down to the singletons 5 and 7.
This takes 11 interval decisions, compared with 16 for checking every step;
the saving grows with \(T/k\), because each certified interval removes an
entire subtree of queries.
Decisions on different intervals do not depend on each other given the trace,
so the queue can be processed in any order, and sibling intervals can be
audited in parallel.

\subsection{Adaptive Splitting}

Algorithm~\ref{alg:sparsecheck} starts with the full trace.
A clean interval is never revisited.
An interval judged positive is split into two nearly equal children.
A positive singleton is added to the error set.
The algorithm does not need to know \(k\) in advance and can stop early under
a call budget, returning unresolved positive intervals rather than unsupported
singleton claims.

\begin{algorithm}[t]
\caption{\method{} localization and repair}
\label{alg:sparsecheck}
\begin{algorithmic}[1]
\Require problem \(x\), trace \(\trace\), checkpoints \(s_{0:T}\),
global risk \(\delta\), repair radius \(h\)
\State \(Q\gets\{[1,T]\}\), \(\widehat E\gets\emptyset\)
\State \(\delta_{\mathrm{loc}}\gets\delta/(2T-1)\)
\While{\(Q\neq\emptyset\)}
    \State remove an interval \(I=[\ell,r]\) from \(Q\)
    \State \(b\gets\audit(I,\delta_{\mathrm{loc}})\) using the SPRT
    \If{\(b=0\)}
        \State \textbf{continue} \Comment{certify all steps in \(I\)}
    \ElsIf{\(\ell=r\)}
        \State \(\widehat E\gets\widehat E\cup\{\ell\}\)
    \Else
        \State \(m\gets\lfloor(\ell+r)/2\rfloor\)
        \State \(Q\gets Q\cup\{[\ell,m],[m+1,r]\}\)
    \EndIf
\EndWhile
\State merge \(\{[e-h,e+h]:e\in\widehat E\}\) into windows \(\mathcal W\)
\For{\([\ell,r]\in\mathcal W\) from left to right}
    \State regenerate \(z_{\ell:r}\) conditioned on \(s_{\ell-1}\) and \(s_r\)
\EndFor
\State re-run localization on modified windows
\State \Return repaired trace and residual suspect intervals
\end{algorithmic}
\end{algorithm}

\subsection{Targeted Constrained Repair}
\label{sec:repair}

Localization is useful only if trusted work is preserved.
For each detected step \(e\), we form a radius-\(h\) window and merge
overlapping or adjacent windows.
The generator receives the last trusted checkpoint before the window and,
when semantically meaningful, the first trusted checkpoint after it.
It is asked to produce a replacement derivation that connects these boundary
states, and it proposes several candidates per window.
Windows are repaired from left to right, because a repair can change the
checkpoint on which a later window starts.
Each repaired window is audited again with the same SPRT, and only modified
windows are re-audited, so certified regions keep their certificates.
If no candidate passes, the algorithm expands the window once;
only then does it fall back to suffix regeneration.
If the total budget is exhausted first, the method returns the original
answer or the last verified candidate rather than an unaudited rewrite.

This design differs from truncating at one error location: multiple disjoint
regions can be repaired while later trusted structure is retained.
It also avoids claiming that text outside a localized region is immutable:
the radius and fallback allow repair when an error has propagated.

\section{Analysis}

Assume for clarity that \(T\) is a power of two; padding with known-clean
steps changes no result.

\begin{theorem}[Number of interval decisions]
\label{thm:decisions}
Under a noiseless interval oracle, if a length-\(T\) trace has \(k\geq1\)
faulty steps, \method{} makes
\[
  O\!\left(k\left[1+\log_2(T/k)\right]\right)
\]
interval decisions.
\end{theorem}

\begin{proof}
At depth \(d\), at most \(\min(2^d,k)\) intervals contain an error.
Only children of such intervals are queried, so the number of queried nodes at
the next depth is at most \(2\min(2^d,k)\).
Summing the geometric prefix through depth \(\lfloor\log_2 k\rfloor\) gives
\(O(k)\); each of the remaining
\(\log_2 T-\log_2 k\) levels contributes at most \(2k\).
\end{proof}

\begin{proposition}[Audited-token volume]
\label{prop:tokens}
Before repeated sampling, the total number of trace steps read by all interval
decisions is \(O(T(1+\log(k+1)))\).
\end{proposition}

\begin{proof}
At depth \(d\), queried intervals have total length at most
\(\min(T,2kT/2^d)\).
The first \(O(\log(k+1))\) levels contribute at most \(T\) each, and the
remaining geometric tail contributes \(O(T)\).
\end{proof}

For one error, the token volume is therefore linear even though the algorithm
localizes the exact step.
For dense errors, \method{} smoothly approaches exhaustive verification.

\begin{theorem}[Family-wise exact recovery]
\label{thm:recovery}
Under Assumption~\ref{ass:noise}, suppose each interval SPRT has type-I and
type-II error at most \(\delta/(2T-1)\).
Then
\[
  \Pr[\widehat E=E]\geq1-\delta.
\]
Moreover, the expected verifier calls are
\[
O\!\left(
\frac{k[1+\log(T/k)]\log(T/\delta)}
{(1-2\epsilon)\log((1-\epsilon)/\epsilon)}
\right).
\]
\end{theorem}

\begin{proof}
Exact localization follows whenever every queried interval is classified
correctly.
There are no more than \(2T-1\) possible interval-tree nodes, so a union bound
gives total failure probability at most \(\delta\), even though the set of
queried nodes is adaptive.
For the sample bound, the expected stopping time of the SPRT is proportional
to its threshold divided by the Bernoulli KL divergence
\((1-2\epsilon)\log((1-\epsilon)/\epsilon)\).
Multiplying by Theorem~\ref{thm:decisions} proves the result.
\end{proof}

\paragraph{Interpretation.}
The logarithmic risk term is the price of reliable decisions from a fallible
verifier.
The structural gain remains: atomic verification pays that price \(T\) times,
whereas \method{} pays it only along branches that contain errors.

\section{Experiments}
\label{sec:experiments}

We evaluate \method{} at two levels.
Section~\ref{sec:controlled} tests the localization algorithm in isolation
under a known noisy-oracle model, and
Sections~\ref{sec:protocol}--\ref{sec:ablation} evaluate it end to end on four
reasoning benchmarks, reporting accuracy (Table~\ref{tab:e2e}), cost
(Table~\ref{tab:cost} and Figure~\ref{fig:tradeoff}), localization
(Figure~\ref{fig:localization}), and ablations (Table~\ref{tab:ablation}).

\subsection{Controlled Study}
\label{sec:controlled}

\paragraph{Setup.}

For each condition, we sample \(k\) faulty positions uniformly without
replacement in a length-\(T\) trace.
The interval oracle returns whether an interval intersects the error set and
independently flips the answer with probability
\(\epsilon\in\{0.05,0.10,0.20\}\).
We compare \method{} with \textsc{Stepwise}, which applies the same SPRT and
global family-wise risk target to all \(T\) singleton steps.
Thus, differences come from interval search rather than a weaker reliability
standard.
We use \(\delta=0.05\), 500 trials per condition, lengths
\(T\in\{32,64,128,256\}\), and \(k\in\{1,2,4\}\).

\begin{figure}[t]
    \centering
    \includegraphics[width=\columnwidth]{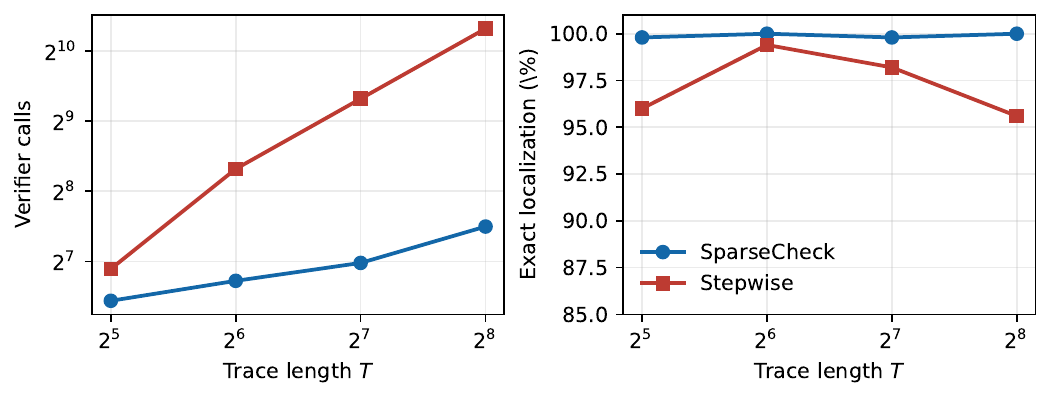}
    \caption{Controlled scaling with \(k=2\) errors and verifier error
    \(\epsilon=0.10\).  Both methods target family-wise error at most 0.05.
    \method{} grows logarithmically in trace length for fixed \(k\), while
    stepwise verification grows linearly.}
    \label{fig:scaling}
\end{figure}

\paragraph{Results.}

Figure~\ref{fig:scaling} shows the predicted scaling separation.
At \(T=256\), \textsc{Stepwise} requires about 1,280 verifier calls across
sparsity levels, while \method{} uses 107, 181, and 308 calls for one, two, and
four errors (Table~\ref{tab:main}).
The resulting reductions are 12.0\(\times\), 7.1\(\times\), and
4.2\(\times\).

\begin{table}[t]
\centering
\small
\setlength{\tabcolsep}{4pt}
\begin{tabular}{lrrrr}
\toprule
Method & \(k\) & Exact (\%) & Calls & Reduction \\
\midrule
\multirow{3}{*}{\method}
 & 1 & 100.0 & 106.8 & 12.0\(\times\) \\
 & 2 & 100.0 & 180.7 & 7.1\(\times\) \\
 & 4 & 100.0 & 307.9 & 4.2\(\times\) \\
\midrule
\multirow{3}{*}{\textsc{Stepwise}}
 & 1 & 95.4 & 1278.3 & 1.0\(\times\) \\
 & 2 & 95.6 & 1279.9 & 1.0\(\times\) \\
 & 4 & 95.8 & 1280.8 & 1.0\(\times\) \\
\bottomrule
\end{tabular}
\caption{Localization at \(T=256\), \(\epsilon=0.10\), and
\(\delta=0.05\) over 500 trials. ``Exact'' requires no missed errors and no
false positives.  The observed 100\% is a finite-sample result, not a claim of
zero population error.}
\label{tab:main}
\end{table}

At \(k=2\), increasing verifier noise from 5\% to 20\% raises \method{} calls
from 129 to 337, but exact recovery remains 100\% in 500 trials.
The stepwise baseline rises from 853 to 2,988 calls.
This behavior follows Theorem~\ref{thm:recovery}: noise changes the repeated
samples needed per decision, while sparsity changes the number of decisions.

The baseline's empirical exact recovery can be below \method{} despite sharing
the same 5\% family-wise upper bound.
The reason is multiple testing: \textsc{Stepwise} always exposes all \(T\)
decisions to residual error, whereas \method{} usually queries a small subset
and uses the more conservative allocation \(\delta/(2T-1)\).

\begin{table*}[t]
\centering
\small
\setlength{\tabcolsep}{5.2pt}
\begin{tabular}{lrrrrr}
\toprule
Method & MATH-500 & AIME & LiveCodeBench & Tool use & Mean \\
\midrule
Greedy & 44.8 & 18.3 & 36.0 & 41.6 & 35.2 \\
SC@8 & 51.2 & 24.2 & 43.0 & 48.0 & 41.6 \\
\textsc{Full-Refine} & 49.8 & 22.5 & 40.8 & 45.8 & 39.7 \\
Stepwise PRM & 52.4 & 26.7 & 44.0 & 49.0 & 43.0 \\
Tree of Thoughts & 53.8 & 28.3 & 45.5 & 50.2 & 44.5 \\
OmegaPRM & 54.4 & 29.2 & 46.3 & 51.0 & 45.2 \\
\midrule
\method{} & \textbf{55.6} & \textbf{30.0} & \textbf{47.0} &
\textbf{52.6} & \textbf{46.3} \\
\midrule
Oracle lattice reachability & 58.8 & 33.3 & 50.0 & 56.0 & 49.5 \\
\bottomrule
\end{tabular}
\caption{Accuracy and pass@1 (\%) under matched token caps. The mean weights
the four tasks equally. The oracle row reports lattice reachability, an upper
bound for the repair methods that read the shared candidate lattice rather
than a deployable method.}
\label{tab:e2e}
\end{table*}

\subsection{End-to-End Setup}
\label{sec:protocol}

\paragraph{Tasks.}
We evaluate on 1,520 test problems from four domains: MATH-500 (500
problems; \citealp{hendrycks2021math}), AIME 2021--2024 (120), 400 problems
from a fixed LiveCodeBench release \citep{jain2025livecodebench}, and 500
InterCode tasks (250 SQL and 250 Bash; \citealp{yang2023intercode}), which we
report as tool use.
Mathematical traces are segmented at displayed equations and discourse
markers; code traces at statements and execution events; tool traces at
actions and observations.
A disjoint development set of 256 problems (64 per domain, drawn from the
MATH training set, AIME 2017--2020, an earlier LiveCodeBench time window, and
the InterCode training splits) is the only data used to tune prompts,
thresholds, and the repair radius.
All sample identifiers and data versions are fixed in a manifest before any
run.
For localization, two annotators mark the faulty steps and error types of 300
failed traces, 75 per domain.

\paragraph{Models and verifier.}
The generator is Qwen2.5-7B-Instruct and the verifier is
Qwen2.5-32B-Instruct \citep{yang2024qwen25}, both served with vLLM
\citep{kwon2023vllm} in BF16.
The generator samples at temperature 0.7 with top-\(p=0.95\) and at most
4,096 tokens per call.
The verifier samples interval judgments at temperature 0.3, and only its first
\texttt{CLEAN} or \texttt{CONTAINS\_ERROR} label is read.
Its symmetric error rate is calibrated on 800 held-out intervals (200 per
domain, half clean and half erroneous).
We set \(\epsilon=0.20\) and a per-trace family-wise risk \(\delta=0.05\),
so \(\delta_{\mathrm{loc}}=\delta/(2T-1)\), and cap each interval at 31
verifier samples.

\paragraph{Repair.}
Repair starts with radius \(h=1\).
Adjacent or overlapping windows are merged and repaired from left to right.
Each window receives four candidates, which must connect both trusted
checkpoints.
If none passes, the window is expanded once to \(h=2\) with four new
candidates, and only then does repair fall back to four full-suffix
candidates.
Every modified window is audited again.

\paragraph{Candidate lattice.}
To compare repair methods on identical candidates, all candidates are
generated in advance and cached as a frozen lattice for each problem.
The lattice contains the initial trace, four candidates per repair window,
four more after expansion to \(h=2\), and four full suffixes, and each
candidate is determined by the problem identifier, node identifier, candidate
index, and a global seed.
All repair methods read the same lattice; verifier verdicts can only filter
candidates and never trigger new generations.
\emph{Oracle lattice reachability} is the percentage of problems whose lattice
contains at least one candidate that the task metric judges correct.

\paragraph{Systems and budgets.}
We compare greedy decoding, self-consistency with eight samples (SC@8), one
full critique-and-rewrite pass (\textsc{Full-Refine}), stepwise process-reward
repair, Tree of Thoughts, OmegaPRM-style first-error search, and \method{}.
All methods share the same checkpoints and initial traces, and each receives
at most 16k generated tokens and 16k verifier-input tokens per problem, counted
with the models' tokenizers.
A method that exhausts its budget returns the original answer or its last
verified candidate.
All runs use one server with eight NVIDIA A100 80\,GB GPUs: two GPUs serve two
generator replicas, and the remaining six serve three verifier replicas with
tensor parallelism 2.
CUDA, PyTorch, vLLM, and model revisions are pinned and recorded.

\paragraph{Metrics.}
We use exact answer accuracy for MATH-500, normalized exact match for AIME,
pass@1 for LiveCodeBench, and environment success for InterCode, and report
their unweighted mean as the aggregate score.
Efficiency metrics include verifier calls, verifier input tokens, newly
generated repair tokens, and the fraction of original trace steps retained.
Localization is measured by step-level F1, accepting a prediction within one
annotated step to account for segmentation ambiguity.

\subsection{Main Results}

In Table~\ref{tab:e2e}, \method{} attains the highest mean score, 46.3,
which is 1.1 points above OmegaPRM, 1.8 points above Tree of Thoughts, and 3.3
points above stepwise PRM repair.
It improves over OmegaPRM on every task, by 1.2 points on MATH-500, 0.8 on
AIME, 0.7 on LiveCodeBench, and 1.6 on tool use.
The largest gain occurs on tool use, where explicit state observations most
closely match the interval-verifier abstraction.
Full refinement, which rewrites the entire trace, falls below self-consistency
(39.7 vs.\ 41.6), consistent with the cost of discarding correct steps.
Oracle lattice reachability averages 49.5, leaving 3.2 points of headroom
above \method{}.

\begin{figure*}[t]
    \centering
    \includegraphics[width=0.82\textwidth]{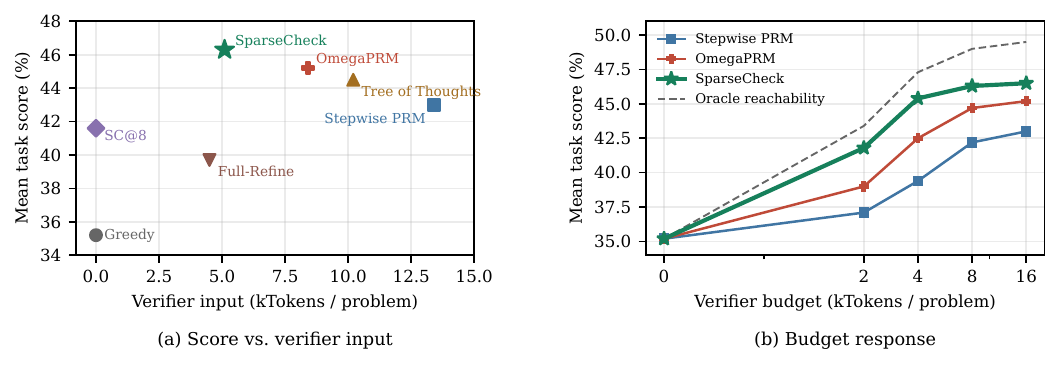}
    \caption{(a)~Mean task score versus verifier input per problem.
    (b)~Mean task score as the verifier budget increases; the dashed line is
    budget-constrained oracle reachability.}
    \label{fig:tradeoff}
\end{figure*}

Table~\ref{tab:cost} breaks down the cost per problem.
Among methods that verify intermediate steps, \method{} issues the fewest
verifier calls, 9.4 compared with 18.8 for OmegaPRM and 50.8 for stepwise PRM,
a 2.0$\times$ and 5.4$\times$ reduction.
Local repair generates the fewest new tokens of all methods (3.3k) and retains
81\% of the original trace, compared with 57\% for OmegaPRM and 74\% for
stepwise PRM, whereas self-consistency and full refinement discard the entire
trace.

\begin{table}[t]
\centering
\small
\setlength{\tabcolsep}{3.2pt}
\begin{tabular}{lrrrr}
\toprule
Method & Calls & V-kTok & R-kTok & Keep \% \\
\midrule
SC@8 & 0.0 & 0.0 & 15.8 & 0 \\
\textsc{Full-Refine} & 1.0 & 4.5 & 8.8 & 0 \\
Stepwise PRM & 50.8 & 13.4 & 3.8 & 74 \\
Tree of Thoughts & 25.6 & 10.2 & 9.6 & 38 \\
OmegaPRM & 18.8 & 8.4 & 6.1 & 57 \\
\method{} & 9.4 & 5.1 & \textbf{3.3} & \textbf{81} \\
\bottomrule
\end{tabular}
\caption{Per-problem verifier calls, verifier input in thousands of tokens
(V-kTok), generated repair tokens in thousands (R-kTok), and percentage of the
original trace retained.}
\label{tab:cost}
\end{table}

Figure~\ref{fig:tradeoff} relates quality to verifier cost.
In panel~(a), \method{} attains the highest score with 5.1k verifier-input
tokens per problem, 62\% fewer than stepwise PRM, 50\% fewer than Tree of
Thoughts, and 39\% fewer than OmegaPRM.
Panel~(b) sweeps a shared verifier budget.
\method{} leads at every budget, by 2.8 points over OmegaPRM at 2k tokens and
2.9 points at 4k, and with 4k tokens (45.4) it already exceeds OmegaPRM at 16k
(45.2).
Its curve saturates near 8k tokens, consistent with broad clean intervals
terminating early, while the oracle ceiling continues to rise from 47.3 at 4k
to 49.5 at 16k.

\subsection{Localization Analysis}

\begin{figure}[t]
    \centering
    \includegraphics[width=0.85\columnwidth]{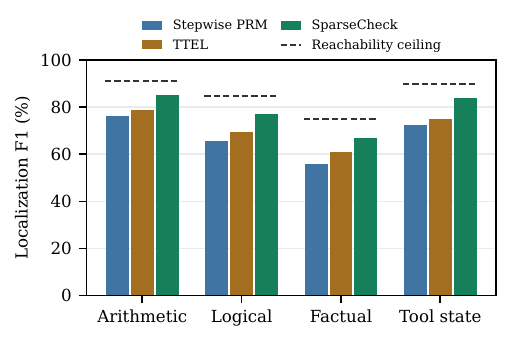}
    \caption{Within-one-step localization F1 by annotated error type. Dashed
    lines mark the localization reachability ceiling.}
    \label{fig:localization}
\end{figure}

Figure~\ref{fig:localization} breaks localization F1 down by annotated error
type.
\method{} outperforms TTEL on every type, by 6.4 points on arithmetic, 7.4 on
logical, 6.0 on factual, and 8.8 on tool-state errors.
Localization is most accurate for arithmetic (85.2) and tool-state errors
(84.0), whose boundary states provide concrete consistency checks, and least
accurate for factual errors (66.8), which require external knowledge.
The remaining gap to the reachability ceiling is largest for logical and
factual errors (8.0 and 8.2 points), consistent with these transitions being the
least externally auditable.

\subsection{Ablations}
\label{sec:ablation}

\begin{table}[t]
\centering
\small
\setlength{\tabcolsep}{3.5pt}
\begin{tabular}{lrrr}
\toprule
Variant & Score & Loc.\ F1 & Calls \\
\midrule
\method{} & \textbf{46.3} & \textbf{78.2} & 9.4 \\
\quad single verifier sample & 44.8 & 70.6 & \textbf{4.7} \\
\quad fixed 5-vote audit & 45.6 & 75.1 & 15.8 \\
\quad no right checkpoint & 44.4 & 69.8 & 10.2 \\
\quad stop after first error & 44.7 & 72.2 & 7.1 \\
\quad regenerate full suffix & 46.0 & 76.8 & 9.4 \\
\quad no post-repair audit & 45.4 & 74.0 & 8.0 \\
\bottomrule
\end{tabular}
\caption{Ablations of \method{}: mean task score (\%), within-one-step
localization F1 (\%), and verifier calls per problem.}
\label{tab:ablation}
\end{table}

Table~\ref{tab:ablation} shows that endpoint checkpoints are the most
important component: removing the right boundary state lowers localization F1
by 8.4 points and the mean task score by 1.9 points.
Replacing the SPRT with a single verifier sample halves the number of calls
but lowers localization F1 by 7.6 points and the score by 1.5 points, whereas
a fixed five-vote audit uses 68\% more calls than the adaptive SPRT and is
still less accurate.
Stopping after the first detected error lowers localization F1 by 6.0 points,
consistent with the value of localizing multiple errors.
Regenerating the full suffix nearly preserves the score ($-$0.3 points), so
local repair mainly preserves trusted structure rather than adding accuracy,
and skipping the post-repair audit costs 0.9 points.

\section{Related Work}

\paragraph{Test-time reasoning search.}
Chain-of-thought prompting and self-consistency established explicit reasoning
and sampling as effective inference procedures
\citep{wei2022chain,wang2023selfconsistency}.
Tree of Thoughts and Language Agent Tree Search treat reasoning as search over
partial states \citep{yao2023tree,zhou2023lats}.
Structured approaches make dependencies between steps explicit: SWAP plans
over an entailment graph of reasoning steps \citep{xiong2025deliberate}, and
MLR alternates between a high-level planner that emits structured step
descriptors and a low-level executor \citep{xiong2026enhancing}.
Recent work studies how to allocate inference compute adaptively
\citep{snell2024scaling,wu2024inference}, including how much retrieved
evidence a search-augmented agent should acquire \citep{xiong2026adaptive}.
\method{} is complementary: it audits and repairs an existing trace under a
sparse-error model, spending verification only where an error remains
possible.

\paragraph{Process verification.}
Outcome verifiers can rerank complete solutions but provide no credit to
individual steps \citep{cobbe2021training}.
Process supervision scores every intermediate step
\citep{uesato2022solving,lightman2023verify}, so its cost grows linearly with
trace length, and Math-Shepherd and OmegaPRM obtain the required step labels
from Monte Carlo rollouts \citep{wang2024mathshepherd,luo2024omegaprm}.
\method{} instead queries intervals between checkpoints, so a single clean
verdict can certify many steps, and it aggregates repeated noisy verdicts with
a sequential test rather than trusting a single score.
Because it needs only binary interval verdicts, any prompted or trained
verifier can be used, and the objective is online multi-error localization
rather than PRM data collection.

\paragraph{Error localization and repair.}
OmegaPRM uses binary search to locate a first error through rollout
correctness; ELPO turns a related first-irrecoverable-step signal into a policy
optimization objective \citep{luo2024omegaprm,liang2026elpo}.
TTEL uses feedback-conditioned token-probability changes to choose a truncation
point for inference-time branching \citep{chitale2026ttel}.
These methods target the first error and regenerate everything after it,
which repeats work when later steps remain valid.
\method{} differs in three respects: it needs only black-box interval
verdicts, localizes an unknown number of disjoint errors, and controls
family-wise localization risk under noisy judgments; its repair then rewrites
only windows between trusted checkpoints.
Its lineage is adaptive group testing
\citep{dorfman1943detection,hwang1972generalized}, with reasoning intervals as
pools and faulty steps as defective items, combined with sequential hypothesis
testing \citep{wald1945sequential}.

\section{Conclusion}

\method{} reframes reasoning repair as sparse noisy group testing.
Rather than attaching a verifier call to every step, it certifies large clean
regions and spends computation only where evidence indicates an error.
The resulting cost scales with the number of mistakes, supports explicit
family-wise risk control, and naturally feeds a constrained local-repair
procedure.
The next empirical question is not whether interval search works under its
model, but where real reasoning traces and verifiers approximate that model
well enough to deliver end-to-end gains.

\section*{Limitations}

The guarantees of \method{} rest on an interval-verifier model, and its
practical strength grows with how auditable the intermediate states are:
localization is most accurate where checkpoints admit concrete consistency
checks, such as arithmetic and tool states.
Replacing the symmetric-noise SPRT with confidence sequences and diversifying
verifier samples are natural ways to extend the guarantees to correlated or
heterogeneous verifier errors.
The method targets externally generated rationales, program traces, and tool
trajectories, where such checkpoints are readily available.

\bibliography{refs}

\end{document}